\documentclass[10pt]{article}
\usepackage[letterpaper,textwidth=6.75in,textheight=8.75in,top=1in]{geometry}
\usepackage{times}
\usepackage{graphicx}
\usepackage{booktabs}
\usepackage{amsmath}
\usepackage[superscript,biblabel]{cite}
\usepackage{caption}
\usepackage{titlesec}
\usepackage{xurl}
\usepackage[hidelinks]{hyperref}
\titleformat{\section}{\centering\bfseries\fontsize{11}{13}\selectfont\MakeUppercase}{\thesection.}{0.5em}{}
\titleformat{\subsection}{\bfseries\fontsize{11}{13}\selectfont}{\thesubsection}{0.5em}{}
\titlespacing{\section}{0pt}{9pt}{5pt}
\newcommand{\refpenalties}{\clubpenalty=10000 \widowpenalty=10000 }

\begin{document}

\begin{center}
{\fontsize{16}{19}\selectfont\bfseries Shared errors across segmentation architectures limit\\[2pt]
the accuracy of automated ejection fraction\par}
\vspace{9pt}
{\fontsize{12}{14}\selectfont Eshan Iyer$^{a}$ and Joshua V. Stough$^{b}$\par}
\vspace{3pt}
{\small $^{a}$Thomas Jefferson High School for Science and Technology, Alexandria, VA, USA\\
$^{b}$Department of Computer Science, Bucknell University, Lewisburg, PA, USA\par}
\vspace{4pt}
{\small Preprint. A companion paper on decision support near clinical EF
cut points is under review at SPIE Medical Imaging 2027;\cite{iyer2027} a
version of the present work is intended for MIDL or ISBI 2027.\par}
\end{center}
\suppressfloats[t]

\vspace{4pt}
\begin{center}\bfseries ABSTRACT\end{center}
\noindent We trained five segmentation architectures, among them attention and
transformer variants of the U-Net, to measure left-ventricular ejection
fraction (EF) from outlines of the ventricle, as clinicians do. All five
reach a mean absolute error (MAE) of 5.9 to 6.2 percentage points on
EchoNet-Dynamic. We show that they are, in effect, a single
model. Their per-study errors correlate at 0.93 to 0.96, so an ensemble of
them gains almost nothing, and test-time augmentation or dropout sampling
changes a segmentation network's MAE by 0.11 points or less. Across
EchoNet-Dynamic, CAMUS and ACDC cardiac MRI, networks of different
architectures outline the ventricle more like one another than like the
expert. We then changed one design factor at a time on EchoNet-Dynamic.
Architecture, seed, loss, training data and pretraining all left the
errors of two models correlated at 0.77 or more. Only a change of pipeline
broke this pattern without costing accuracy. A 3D convolutional network
that regresses EF directly from the video errs differently (error
correlation about 0.3 with the segmentation models) and on its own beats
all five, with an MAE of 4.7 from 16 frames and about 4.2 from 64. A weighted average of the two pipelines reaches 3.9, and cardiac
MRI shows the same contrast between and within pipelines, with weaker
correlations overall. Linear probes suggest why: given the same two
frames, the video network's features predict EF better than the
segmentation network's. These results place the accuracy limit in the
segmentation pipeline rather than in its architecture, so a new
segmentation architecture is unlikely to lower it.

\vspace{5pt}

\section{Introduction}

Ejection fraction (EF) is the percentage of the left ventricle's
end-diastolic volume that is ejected with each beat, and it is the most
widely used measure of cardiac function. The standard automated method
copies the clinical one. A network segments the left ventricle in the
end-diastolic (ED) and end-systolic (ES) frames, Simpson's method gives
each volume, and EF follows from the two volumes. We call this the
segmentation pipeline. The alternative we study, direct video regression,
trains a 3D convolutional network to output EF from a clip of the video
without any segmentation. We use the term estimation pipeline for this
choice of steps from pixels to an EF value; architecture, loss, training
data and random seed are choices made inside a pipeline.

We report EF errors in percentage points. A prediction of 55 percent for
a true EF of 60 percent is an error of 5 points, and the mean absolute
error (MAE) averages these errors over the test studies. On
EchoNet-Dynamic,\cite{ouyang2020} five segmentation architectures that we
trained (BatchNorm and GroupNorm U-Nets, an attention U-Net, a U-Net with
temporal context, and a TransUNet-style model) all reach a Dice overlap of
about 0.93 with the reference masks and an MAE between 5.86 and 6.19.
One reading of this narrow spread is that a better architecture is still
to be found. We test another: that the five models behave as one
estimator and that the limit belongs to the segmentation pipeline.

\begin{figure}[!tb]
\centering
\includegraphics[width=\textwidth]{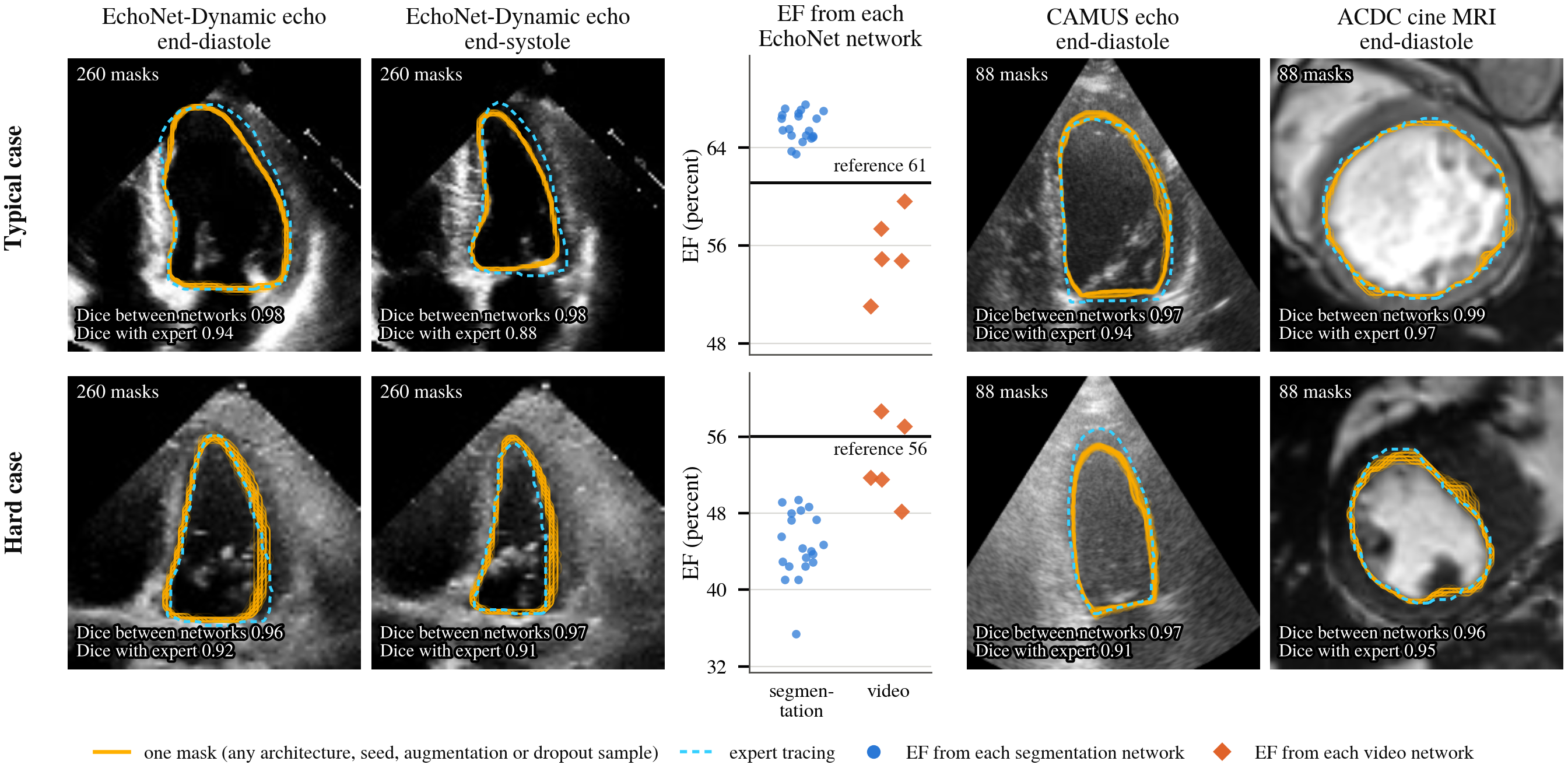}
\caption{\textbf{Different segmentation networks draw nearly the same
ventricle.} Amber: left-ventricle outlines from the segmentation networks
of Section~\ref{sec:methods}, each under the eight test-time augmentations
(mapped back to the frame), plus 20 dropout samples from the
first seed of each architecture. For EchoNet-Dynamic these are five
architectures with four seeds each (260 outlines per frame); for CAMUS and
ACDC, a U-Net with four seeds and an attention U-Net with two (88
outlines). Dashed cyan: expert tracing. Panel values: mean Dice between
the unaugmented networks, and their mean Dice with the expert. Middle
column: EF from each of the 20 EchoNet-Dynamic segmentation networks
(blue) and each of the five 16-frame video networks (orange) against the
reference EF (black line).
Cases were picked by rule: for EchoNet-Dynamic, the test studies at the
median (typical) and 90th percentile (hard) of the
absolute shared error (Section~\ref{sec:shared}); for CAMUS and ACDC, the
test views or patients at the median and 10th percentile of the U-Net
ensemble's Dice with the expert on the end-diastolic frame (for ACDC, its
middle slice). No case was chosen by how the video networks did. Over whole
test sets, networks of different architectures agree with one another
more closely than with the expert: mean Dice 0.97 against 0.93 on
EchoNet-Dynamic, 0.96 against 0.93 on CAMUS and 0.94 against 0.92 on
ACDC.}
\label{fig:teaser}
\end{figure}

\begin{figure}[!tb]
\centering
\includegraphics[width=\textwidth]{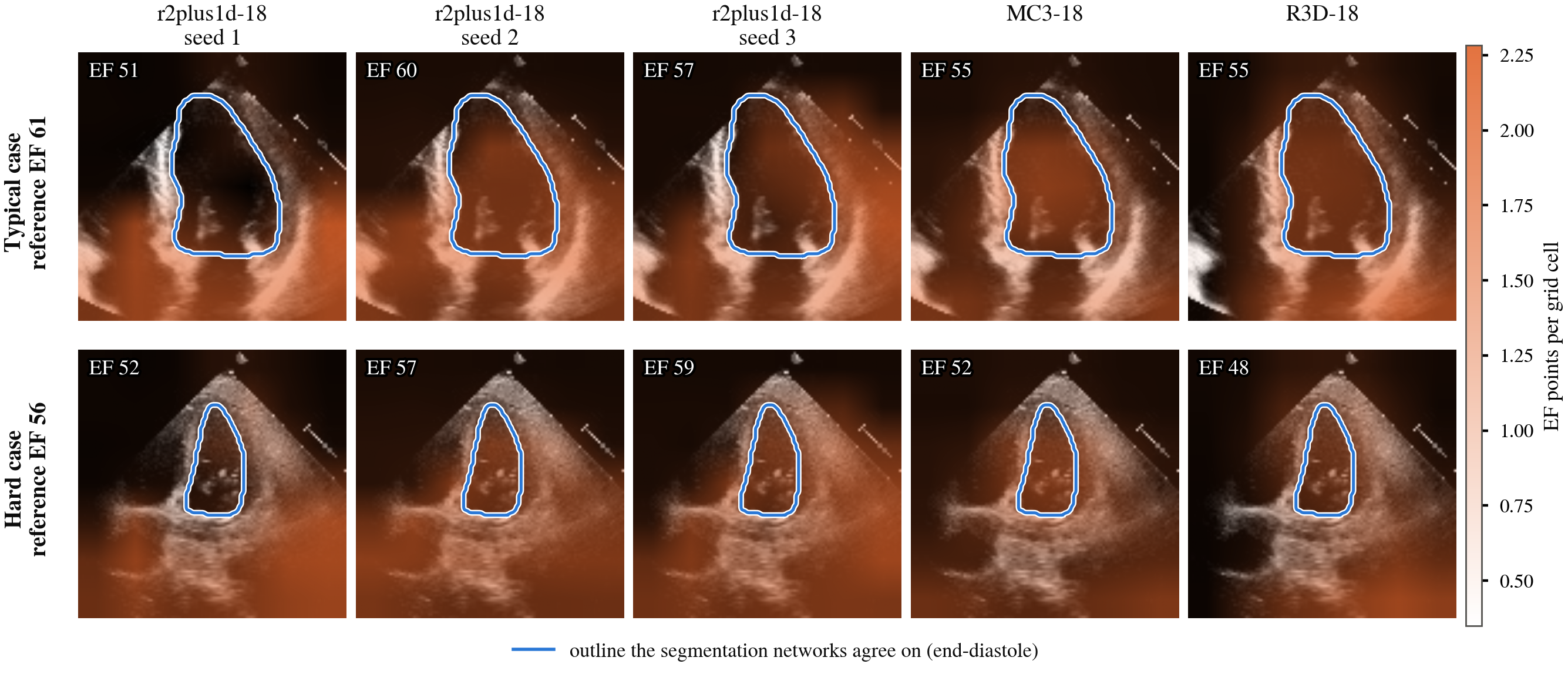}
\caption{\textbf{Where the video networks' estimates come from.} HiResCAM
maps (Section~\ref{sec:methods}) of the five 16-frame video networks for
the two EchoNet-Dynamic cases of Figure~\ref{fig:teaser}, summed over the
clip and drawn on the end-diastolic frame. Orange shows how many EF points
each cell of a 7 by 7 grid contributes, from 0.35 (no colour) to 2.3; the
cells of a map add up to the estimate printed in the panel, less an output
bias of at most 0.12 points.
Blue: the outline the segmentation networks agree on. The maps are diffuse:
no cell carries more than 4.5 percent of an estimate, and the share inside
the blue outline is close to the outline's share of the frame (ratio 0.7
to 1.4). Even the parts of each map over the black background outside the
imaging sector (42 to 45 percent of the frame) carry 30 to 38 percent of the
estimate, consistent with every cell seeing a large part of the frame. Each
network keeps nearly the same map from one case to the other (correlation
0.93 to 0.99), while the maps of different networks correlate at 0.43 to
0.86.}
\label{fig:videomaps}
\end{figure}

For Figure~\ref{fig:teaser} we took a typical and a hard test case
from each of three datasets and drew the left-ventricle outline from each
segmentation network of Section~\ref{sec:methods} under each test-time
augmentation, plus dropout samples from each architecture's first seed
(260 outlines per EchoNet-Dynamic frame, 88 per CAMUS or ACDC frame). The
outlines nearly coincide, even where they all depart from the expert
tracing. In both EchoNet-Dynamic cases all 20 networks miss the reference
EF in the same direction. The five video networks behave differently: they fall below
the reference in the typical case, where every segmentation network falls
above it, and on both sides of it in the hard case. Video networks have no
outline to draw, so Figure~\ref{fig:videomaps} maps where in the frame
each one's estimate comes from instead. The maps are diffuse and differ
from one network to the next.

We first measure how much of each segmentation model's per-study error
is shared with the other models, which had not been quantified for a
continuous clinical measurement. We then change one design factor at a
time. Changing the pipeline lowers the error correlation to 0.26 to 0.33,
while changes of architecture, loss, training data, seed, label or
pretraining leave it at 0.775 or more. Linear probes of the networks'
features suggest that the shared error lies in what the segmentation
networks learn to represent. Finally, we report practical consequences: combined
estimators with MAEs of 4.02 and 3.92, the dependence of the video
network's error on the number of input frames, robustness to image
corruption, and the transfer of the decision support method of our
companion paper.\cite{iyer2027} Subgroup analyses
(Section~\ref{sec:subgroups}) show that the low correlation between the
two pipelines holds in every stratum we examined and that each pipeline
is more accurate in a different EF range, so the gain from combining them
comes from errors that complement each other.

\section{Related work}

\textbf{Model similarity and redundancy.} High-accuracy image classifiers
make mistakes on largely the same examples, which limits the harm of
reusing a test set,\cite{mania2019} and their accuracy under distribution
shift is close to a linear function of their in-distribution
accuracy.\cite{miller2021} In classification, models trained with more
dissimilar methods make mistakes on increasingly different
examples,\cite{gontijo2022} and pools of tabular foundation models show a
ceiling on how diverse their errors can be.\cite{tanna2026} These studies
concern classification. None measures redundancy for a continuous
clinical measurement or changes one design factor at a time to find which
change reduces it.

\textbf{Ensemble theory.} The error of an averaged ensemble contains a
covariance term that grows with the correlation between the members'
errors,\cite{ueda1996} and the unified account of ensemble
diversity\cite{wood2023} states the general point that the gain from
averaging is bounded by how much the members disagree. Ensembles of
different architectures or hyperparameters add diversity in
classification.\cite{zaidi2020,wenzel2020,fort2019} Our results are a
clinical regression case of this bound. Among the segmentation models the
shared part of the error accounts for 96 percent of the error variance,
which leaves almost nothing for averaging to remove, and none of the
changes to training that we tried reduces it.

\textbf{Automated EF.} EchoNet-Dynamic established video-based,
beat-to-beat EF assessment,\cite{ouyang2020} CAMUS is the standard
echocardiography segmentation benchmark,\cite{leclerc2019} and ACDC is
its cardiac MRI counterpart.\cite{bernard2018} Sources of variation in EF
have been studied at the level of the manual tracings.\cite{yuan2021} EF
can be estimated from a single still frame at reduced
accuracy,\cite{snapshot2025} and a benchmark of echocardiography
foundation models found their video encoders insensitive to shuffled
frame order.\cite{cardiobench2026} Both observations fit our frame
experiments (Section~\ref{sec:frames}), in which the video network's
accuracy depends on how many frames it sees and which ones.

\textbf{Decision support.} Our companion paper\cite{iyer2027} shows that
uncertainty measures centered on a model's prediction cannot identify
which studies near a clinical EF cut point have been placed on the wrong
side of it, and it proposes instead a score that uses the population
distribution of EF. Here we test both results on the new estimators
(Section~\ref{sec:decision}).

\section{Data and methods}
\label{sec:methods}

\textbf{Datasets.} EchoNet-Dynamic\cite{ouyang2020} (10{,}030 apical
four-chamber echocardiogram videos, standard split; 1276 of the 1277 test
videos have predictions from every model, the other lacking a
segmentation prediction), CAMUS\cite{leclerc2019} (500 patients) and
ACDC\cite{bernard2018} (150 cine-MRI studies in five diagnostic groups,
analyzed with five-fold cross-validation so that each study is scored by
a model that did not train on it).

\textbf{Segmentation models.} Five architectures: a BatchNorm U-Net (base
width 48), a GroupNorm residual U-Net, an attention-gated U-Net, a U-Net
with temporal context (the target frame and four neighboring frames as
input, at matched capacity) and a TransUNet-style model with a
transformer at the U-Net bottleneck, the network's deepest and
lowest-resolution layer. The TransUNet-style model also reads the target
frame and four neighbors, which a learned gate merges into one feature
map before its encoder. Each was trained on EchoNet frames with a
combined Dice and cross-entropy loss and is used as an ensemble of four
training seeds; by a segmentation model we mean such an ensemble, and we
call its members seeds. Each model segments the ED and ES frames,
computes single-plane Simpson volumes, and takes EF from the two volumes.
The BatchNorm, GroupNorm and attention U-Nets see one frame at a time, and
we call them single-frame models. Per-seed predictions were
saved for four architectures (all but the GroupNorm U-Net), and the
shared-error analyses of Section~\ref{sec:shared} use those four; with
the GroupNorm U-Net included, the ten pairwise error correlations span
the same range. For the spread measures of Section~\ref{sec:decision} and the
averaging tests of Section~\ref{sec:shared}, each of these four models
also yields repeated predictions per study: one from each of its four
seeds and, from its first seed, 20 with dropout left active at test time
(Monte Carlo dropout)\cite{gal2016} and 8 from test-time
augmentation,\cite{wang2019} namely the original input, its mirror
image, rotations by $\pm 6$ degrees with and without mirroring, and
rescaling by $\pm 5$ percent.

\textbf{Networks in Figure~\ref{fig:teaser}.} For CAMUS and ACDC the
figure uses a U-Net with four seeds and an attention U-Net with two,
trained on 400 CAMUS training patients (50 more for validation) and on 80
of ACDC's 100 training patients (20 more for validation). They are separate
from the cross-validated ACDC networks used elsewhere, and every case shown
is a test case. The caption's agreement over whole test sets uses per-frame
Dice values computed for a quality-control study: 12
EchoNet-Dynamic networks (the BatchNorm, GroupNorm residual and attention
U-Nets with four seeds each) on the ED and ES frames of the 1276 test
studies, and the six CAMUS and ACDC networks on 1000 CAMUS frames and 972
ACDC slices from 50 test patients each.
There, agreement between networks is the mean Dice over pairs from
different architectures.

\textbf{Video regression models.} The main video model is
r2plus1d-18,\cite{tran2018} an 18-layer convolutional network that splits
each 3D convolution into a spatial and a temporal step, initialized from
pretraining on the Kinetics-400 action-recognition videos.\cite{kay2017}
It takes sixteen frames of 112 by 112 pixels, sampled at equal intervals
across the video, and is trained end to end to regress the reported EF
with a squared-error loss (AdamW, learning rate $10^{-4}$, weight decay
$10^{-4}$, batch 12, 12 epochs, cosine schedule, random horizontal flips;
we keep the checkpoint with the lowest validation MAE). No segmentation,
volume computation or key-frame selection is involved. For the one-factor
experiments of Section~\ref{sec:axes} we change one setting at a time:
loss (absolute instead of squared error), seed, training-data half,
pretraining or number of input frames. A further network trained with
the Huber loss appears in one combination in Section~\ref{sec:axes}. Two related
networks from the same study,\cite{tran2018} MC3-18 and R3D-18, are
trained with everything else unchanged. Versions with 32, 64 and 128
input frames use the same recipe with more densely sampled frames. At
128 frames the memory limit forced a batch of two. A first run under the
standard protocol had a test MAE of 5.17, after which we changed the
protocol: the reported 128-frame network keeps its batch-normalization
statistics fixed and accumulates gradients to the usual effective batch
of 12.

\textbf{Activation maps.} Figure~\ref{fig:videomaps} maps where in
the frame each video network's estimate comes from. It uses
HiResCAM,\cite{draelos2020} which multiplies the gradient of the
output and the activations of a convolutional layer element by element and
sums over channels.
Grad-CAM\cite{selvaraju2017} instead averages the gradient over positions
and keeps only the positive part of the map. All five 16-frame video
networks end in global average pooling and one linear layer, so at their
last convolutional block the HiResCAM map is an exact decomposition: its
cells sum to the predicted EF minus the output bias, which is 0.05 to 0.12
points here. At that block the gradient is the same at every position and
no cell is negative, so Grad-CAM would give the same map for these
networks. We sum each map over time to a grid of 7 by 7 cells, each
covering 16 by 16 pixels. Every cell of that block sees a large part of
the frame. A map therefore locates the final features that carry the
estimate, and only loosely the pixels behind them.

\textbf{Lighter evaluation for some segmentation variants.} To save
computation, the loss and training-data variants of the segmentation
models (Section~\ref{sec:axes}) are compared with a lighter evaluation.
It segments the same 16 frames the video model sees, treats the mask area
raised to the power 1.5 as a volume, and takes EF from the largest and
smallest of these volumes. Applied to one seed of the BatchNorm U-Net it
gives an MAE of 6.00, against 6.11 for that architecture's four-seed
ensemble under the full pipeline, but the two sets of per-study errors
correlate at only 0.41. The loss and training-data rows of
Table~\ref{tab:axes} therefore compare two models under this lighter
readout. The main comparison between pipelines uses the full pipeline.

\textbf{Combined estimator.} We combine the two pipelines in three steps,
fitting each weight on the validation split (1288 studies). (i) Average
two video networks trained with different seeds. On the test set each
network's prediction is also averaged with its prediction for the
mirror-image clip; on validation it is not. (ii) Take a weighted average
of this video prediction and the segmentation prediction, with the
weight chosen on validation MAE (0.20 for the segmentation term with
32-frame video networks and 0.25 with 64-frame networks; for the 64-frame
version the weight and the line of step (iii) are chosen together). (iii)
Apply a
linear recalibration: the straight line $\mathrm{EF}_{\mathrm{final}} =
a\,\mathrm{EF} + b$ whose slope $a$ and intercept $b$ are fitted by least
squares to the validation reference values ($a = 1.03$ and $b = -1.8$ for
the 32-frame version, $a = 0.99$ and $b = 1.3$ for the 64-frame version).
Such a line removes an overall offset and rescales the predictions to
minimize squared error on validation; here it lowers the test MAE by only
0.03. Among the segmentation models only the BatchNorm U-Net has
validation predictions, so steps (ii) and (iii) are fitted with it; on
the test set the 32-frame version uses the average of four segmentation
architectures and the 64-frame version uses the BatchNorm U-Net. Neither
this substitution nor the missing mirror averaging on validation was
corrected, so the weight and line may be slightly off for the predictor
they are applied to. The numbers of input frames were chosen after
seeing test results for the frame-count curve of
Section~\ref{sec:frames}, so the combined estimators' test MAEs are
optimistic by an amount we have not measured.

\textbf{Evaluation.} All analyses are per study. Besides MAE we report
category accuracy, the percentage of studies whose predicted EF falls in
the same category as the reference EF. The categories are EF below 40
percent, 40 up to 50 percent, and 50 percent or above. They follow the
reduced, mildly reduced and preserved EF categories of the heart-failure
guideline,\cite{heidenreich2022} except that an EF of exactly 40 percent
falls in our middle category rather than in the reduced one, which
changes no reported value by more than 0.1. For a pair of models we
report the Pearson correlation of their signed per-study errors
(predicted minus reference EF) on the common test set, which we call
their error correlation. For a pool of $k$ models whose errors have mean
pairwise correlation $\bar\rho$, the effective number of independent
models is $k/(1+(k-1)\bar\rho)$, which is $k$ for independent errors and
1 for identical ones. Section~\ref{sec:shared} defines the reliability
measures we use. Bootstrap intervals use 2000 resamples of test studies.
Analyses of calls on the wrong side of a clinical threshold follow our
companion paper:\cite{iyer2027} cut points at EF 35, 40 and 50 percent,
which appear in the same guideline, with studies pooled within 5 points
of the nearest cut point. A signal meant to flag wrong-side calls is
scored by the area under the ROC curve (AUROC) for ranking them, where
0.5 is chance.

\section{Accuracy of video and segmentation models}
\label{sec:accuracy}

Table~\ref{tab:accuracy} compares the main estimators on the same 1276
test studies. Each segmentation row is a four-seed ensemble, while each
video row is one trained network, so the comparison favors the
segmentation pipeline; single segmentation seeds average 6.21 (5.96 to
6.56). The three single-frame models and the TransUNet-style model reach MAEs
of 6.04 to 6.19 and the temporal-context model 5.86, and all five place 80.2 to 82.0
percent of studies in the correct EF category. A single video regression
network with 16 input frames reaches an MAE of 4.72 and 84.6 percent
category accuracy, and with 64 frames 4.19 and 87.1 percent. This
advantage depends on the number of input frames. With two frames at
equal intervals the video network is worse than every segmentation model
(7.14), with four it matches them (6.15), and from eight frames on it is
better. Given the two frames on which the segmentation pipeline measures
volumes, ED and ES, it reaches 4.88. The combined estimators of
Section~\ref{sec:methods} reach 4.02 and 3.92, with 87.5 and 87.3 percent
category accuracy. The last column of the table anticipates
Section~\ref{sec:axes}: every segmentation model's errors correlate with
the BatchNorm U-Net's at 0.948 or more, while no video network's exceed
0.48.

\begin{table}[t]
\centering\small
\caption{Accuracy on the 1276 EchoNet-Dynamic test studies. MAE is in EF
percentage points. Category: percentage of studies placed in the correct
EF category (below 40, 40 up to 50, 50 or above). Error corr.:
correlation of the model's per-study errors with those of the BatchNorm
U-Net. Each segmentation row is a four-seed ensemble; each video row is
one network, r2plus1d-18 with frames at equal intervals unless noted.
$^{a}$Sees the target frame and four neighbors. $^{b}$BatchNorm,
attention, temporal-context and TransUNet-style models; this average
includes the BatchNorm U-Net. $^{c}$Prediction averaged with that for the
mirror-image clip. $^{d}$Batch-normalization statistics held fixed
(memory limit).}
\label{tab:accuracy}
\begin{tabular}{lccc}
\toprule
model & MAE & category (\%) & error corr. \\
\midrule
\multicolumn{4}{l}{\textit{Segmentation pipeline (four-seed ensembles)}} \\
BatchNorm U-Net & 6.11 & 82.0 & ref. \\
GroupNorm residual U-Net & 6.04 & 81.4 & 0.95 \\
Attention U-Net & 6.19 & 80.3 & 0.95 \\
Temporal-context U-Net$^{a}$ & 5.86 & 81.4 & 0.96 \\
TransUNet-style$^{a}$ & 6.07 & 80.2 & 0.95 \\
Average of four$^{b}$ & 5.92 & 81.3 & 0.99 \\
\midrule
\multicolumn{4}{l}{\textit{Direct video regression (one network each)}} \\
2 frames & 7.14 & 78.8 & 0.16 \\
2 frames: ED and ES & 4.88 & 85.2 & 0.48 \\
4 frames & 6.15 & 79.1 & 0.20 \\
8 frames & 5.45 & 83.9 & 0.22 \\
16 frames & 4.72 & 84.6 & 0.30 \\
16 frames, MC3-18 & 4.73 & 85.1 & 0.26 \\
16 frames, R3D-18 & 4.90 & 85.0 & 0.33 \\
32 frames$^{c}$ & 4.40 & 86.3 & 0.32 \\
64 frames$^{c}$ & 4.19 & 87.1 & 0.32 \\
128 frames$^{d}$ & 4.44 & 86.1 & 0.29 \\
\midrule
\multicolumn{4}{l}{\textit{Combined estimator (Section~\ref{sec:methods})}} \\
32-frame video pair + segmentation & 4.02 & 87.5 & 0.60 \\
64-frame video pair + segmentation & 3.92 & 87.3 & 0.67 \\
\bottomrule
\end{tabular}
\end{table}

\section{Segmentation models share their errors}
\label{sec:shared}

On the 1276 test studies the error correlations between the four
segmentation architectures range from 0.926 to 0.959 (mean 0.944). By
the formula of Section~\ref{sec:methods}, the four models are worth 1.04
independent models (bootstrap 95 percent interval 1.04 to 1.05). The
average of the four models' errors, which we call the shared error, has
95.8 percent of the variance of a single model's error; for independent
errors the figure would be 25 percent. Its magnitude is essentially the
whole MAE: averaging the four models gives 5.92, no better than the best
single architecture (5.86). The sixteen individual seeds correlate at
about 0.94 within an architecture and barely less across architectures.
On 79 percent of studies all four architectures err in the same
direction, against 12.5 percent expected if their errors were
independent and equally likely to be positive or negative.

\textbf{Test-time augmentation and dropout.} Averaging a network's
predictions over altered copies of its input\cite{wang2019} or over
dropout samples\cite{gal2016} is a long-standing way to try to make them
more accurate. Here it changes little. For the first seed of each of the
four architectures, averaging over the eight test-time augmentations of
Section~\ref{sec:methods} moves a study's EF estimate by 1.1 points on
average but lowers the MAE by only 0.04 to 0.11, and the errors after
averaging correlate with those before at 0.98. Averaging 20 dropout
samples changes the MAE by 0.02 or less (error correlation 0.999).

\textbf{Reliability of the shared error.} If the shared error were noise
from training, two different subsets of the models would disagree about
it. We therefore estimate each study's shared error twice, once from each
of two disjoint pairs of architectures, and correlate the two estimates
across the 1276 studies. This is a split-half reliability, with
architectures in the role that test items play in psychometrics. Four
architectures can be split into two pairs in exactly three ways, and the
result of a single split depends on which split is chosen, so we report
all three. They give correlations of 0.965, 0.973 and 0.977, with
bootstrap 95 percent intervals that together span 0.956 to 0.982. Each
value is the reliability of an average of two architectures. The
Spearman-Brown formula, $2r/(1+r)$, converts it to the reliability of the
average of four, the quantity used in this paper, and gives 0.982 to
0.988. Cronbach's alpha\cite{cronbach1951} summarizes all possible splits
at once and is computed from the variances and covariances of the
errors, which avoids averaging correlation coefficients; their sampling
distribution is bounded at 1 and skewed when the correlation is high.
For the four architectures' errors alpha is 0.985 (95 percent interval
0.982 to 0.988). Averaging the three split correlations after Fisher's
$z$ transformation, $z = \operatorname{artanh} r$, which makes the
sampling distribution of a correlation close to normal, gives 0.972
(0.986 after the Spearman-Brown step), and the plain average differs from
it by less than 0.001. Which studies the segmentation models get wrong,
and in which direction, is therefore reproducible across disjoint sets of
architectures, a property of the study rather than of training noise.
The three splits reuse the same four architectures, so their agreement
with one another is not three independent confirmations. On
ACDC cardiac MRI,\cite{bernard2018} with every study scored out of fold,
two segmentation architectures have an error correlation of 0.715, so
the shared error also appears in a second modality.

We ruled out three simpler explanations. The first is error in the
reference EF. Scoring every model against EF recomputed from the
dataset's own volume tracings, instead of the reported clinical EF, makes
each model slightly worse (MAE higher by 0.07 to 0.14), and the shared
error correlates with the difference between the two references at only
0.15. The second is a global bias. Every segmentation model compresses
the EF range (slope 0.89 of predicted on reference EF), and a straight
line fitted on validation data improves each model's MAE by 0.5 to 0.7
points. The shared error is unchanged, however: its MAE is 5.93 after a
monotone trend in reference EF is removed, and that trend explains only
3.8 percent of its variance. The third is image acquisition: brightness,
contrast, motion and sector size together explain 2.6 percent of the
shared error's variance.

\section{Which design changes lower the error correlation}
\label{sec:axes}

Table~\ref{tab:axes} contains the main result. Each row compares two
models that differ in exactly one respect and reports their error
correlation on the same test set.

\begin{table}[t]
\centering\small
\caption{Which one-factor change lowers the error correlation? Error
correlation between two models that differ in one respect, on the
EchoNet-Dynamic test set unless noted. The EchoNet pairs between
pipelines use the BatchNorm U-Net; the MRI row uses the average of two
segmentation architectures. Apart from cutting the video input to two
frames, which also makes that network far less accurate, only a change
of pipeline brings the correlation below 0.775. $^{\S}$Measured through
the lighter evaluation of Section~\ref{sec:methods}; a readout shared by
both models can raise their correlation. $^{\dagger}$Corrected for
attenuation,\cite{spearman1904} that is, divided by $\sqrt{r_{xx}r_{yy}}$,
where $r_{xx} = 0.95$ is Cronbach's alpha of the direct model's errors
over its three seeds and $r_{yy} = 0.83$ is the Spearman-Brown
reliability of the two-architecture average, computed from their error
correlation of 0.715. Using 0.715 itself would over-correct, to 0.52.
Observed 95 percent interval 0.35 to 0.51.}
\label{tab:axes}
\begin{tabular}{llc}
\toprule
factor changed & pair of models & error corr. \\
\midrule
\multicolumn{3}{l}{\textit{Within the segmentation pipeline}} \\
architecture & BatchNorm vs attention U-Net & 0.948 \\
loss$^{\S}$ & Dice only vs cross-entropy only & 0.906 \\
training data$^{\S}$ & disjoint halves & 0.869 \\
\midrule
\multicolumn{3}{l}{\textit{Within direct video regression}} \\
loss & squared vs absolute error & 0.864 \\
seed & two seeds & 0.837 \\
training data & disjoint halves & 0.828 \\
label & reported vs traced EF & 0.887 \\
pretraining & Kinetics vs none & 0.775 \\
architecture & r2plus1d vs MC3 vs R3D & 0.83--0.86 \\
input frames & 16 vs 2 & 0.537 \\
\midrule
\multicolumn{3}{l}{\textit{Between pipelines}} \\
\textbf{pipeline} & \textbf{segmentation vs video (3 architectures)} & \textbf{0.26--0.33} \\
pipeline (MRI) & segmentation (average of two) vs direct regression & 0.43 (0.48$^{\dagger}$) \\
\bottomrule
\end{tabular}
\end{table}

\begin{figure}[tp]
\centering
\includegraphics[width=\textwidth]{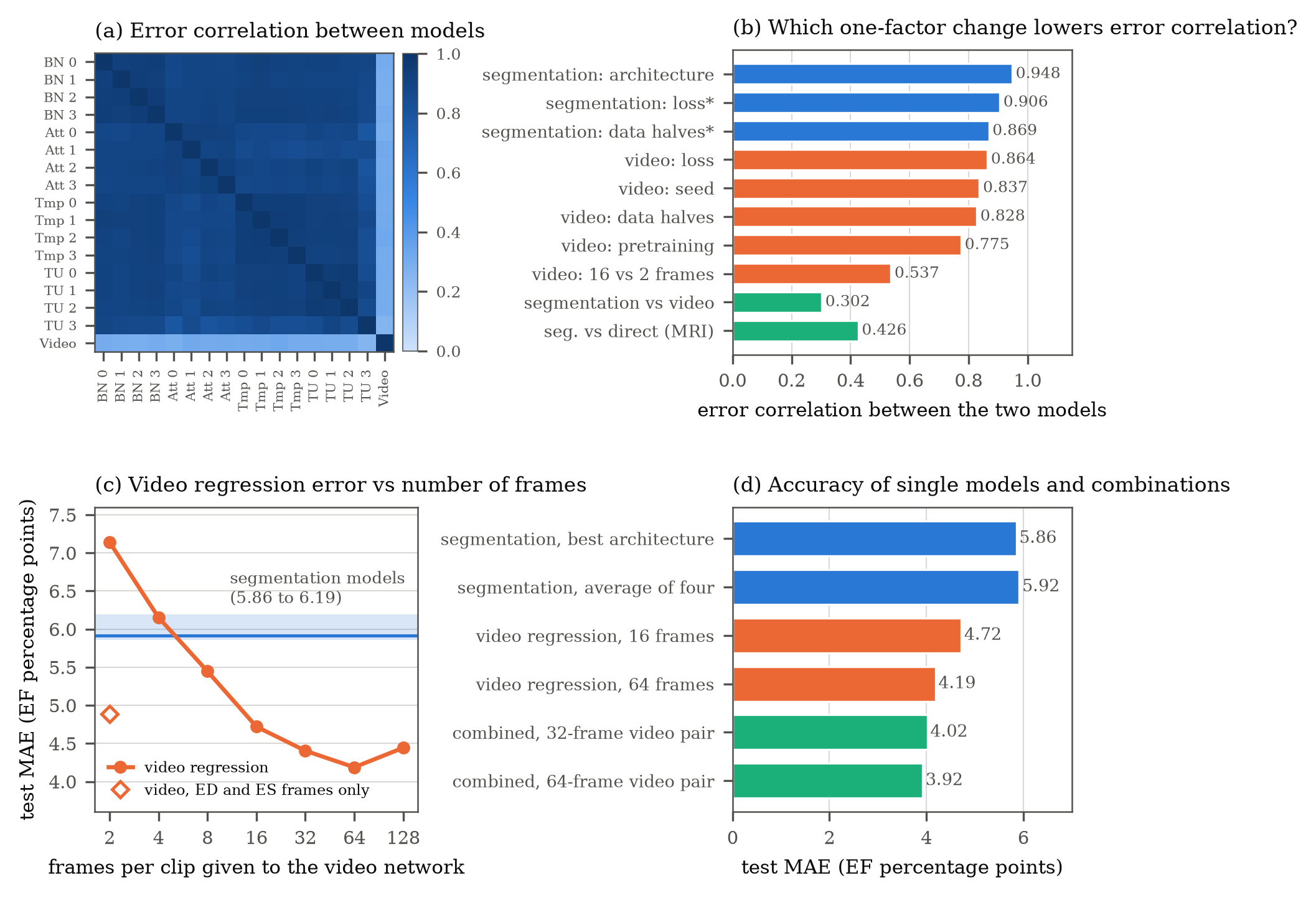}
\caption{(a) Error correlation between sixteen individual segmentation
seeds (four architectures, four seeds each: BN, BatchNorm U-Net; Att,
attention U-Net; Tmp, temporal-context U-Net; TU, TransUNet-style) and the
16-frame video network. The segmentation block is uniformly high and the
video row stands apart. (b) Selected rows of Table~\ref{tab:axes} (blue,
within segmentation; orange, within video regression; green, between
pipelines; * lighter evaluation). Changes within a pipeline leave the
errors correlated at 0.775 or above, except for cutting the video input
to two frames; pairs from different pipelines correlate less, on both
echocardiography and MRI. (c) Video regression error against the number of input frames, with
the five segmentation models shown as a band (their range) and a line
(the average of four). The 32- and 64-frame points average each clip with
its mirror image, and the 128-frame network keeps its batch-normalization
statistics fixed. (d) Test MAE of single models and of the combined
estimators; the segmentation bars are four-seed ensembles.}
\label{fig:main}
\end{figure}

Within the segmentation pipeline, changing the architecture leaves the
errors correlated at 0.948 through the full pipeline, and seeds of one
architecture correlate at about 0.94 (Figure~\ref{fig:main}a,b). Changing
the loss or training on disjoint halves of the data also leaves the
correlation high (0.906 and 0.869), although these two pairs were measured
through the lighter readout, which both models share. The 16-frame video
network, which involves no segmentation, reaches an MAE of 4.72 and has
an error correlation of 0.302 with the BatchNorm U-Net. The low
correlation belongs to the pipeline and not to one network. MC3-18 and
R3D-18 video networks trained the same way reach 4.73 and 4.90, correlate
with the BatchNorm U-Net at 0.261 and 0.328, and correlate with the
r2plus1d network at 0.829 and 0.855, within the range of the other pairs
inside the video pipeline apart from the two-frame one (0.775 to 0.887). The training label does not
explain the low correlation either: a video network trained on EF
recomputed from the volume tracings, instead of the reported EF,
correlates with the reported-EF network at 0.887. On CAMUS, a third
dataset, a video regression network pretrained on echocardiography and
trained on the 800 training views reaches an MAE of 5.91 and correlates
with the CAMUS segmentation model at 0.19. The same recipe starting from
Kinetics weights failed at this cohort size (MAE 32), so on this small
cohort the second pipeline worked only with transfer learning. Cardiac
MRI shows the same structure. Two segmentation architectures correlate at
0.715, two earlier direct-regression variants at 0.557, and segmentation
against those direct models at 0.27 to 0.36; with a stronger three-seed
direct model the correlation is 0.43 (Table~\ref{tab:axes}).

A change of pipeline changes several things at once, and three further
measurements separate them. A video network given only the BatchNorm
U-Net's own input, the two traced ED and ES frames, correlates with
that model at 0.48, against 0.30 for the 16-frame network, so
part of the lower correlation comes from the input frames rather than
from the type of estimator. Keeping the BatchNorm U-Net and changing both
the frames it reads and how EF is computed from them (the lighter
evaluation of Section~\ref{sec:methods} on one seed, against Simpson
volumes on the traced frames for the four-seed ensemble) gives two sets
of errors that correlate at only 0.41. Seeds of one architecture
correlate at about 0.94, so nearly all of that drop comes from the
change of frames and readout. Weaker
video networks also correlate less with the BatchNorm U-Net (0.16 with
two frames at equal intervals), so the size of the errors plays a part
too. The contrast between pipelines is therefore a combination of input
frames, readout and estimator type, and the word pipeline in this paper
should be read that way. Still, apart from cutting the video input to two
frames, which also makes the network far less accurate (MAE 7.14), no
change within a pipeline in Table~\ref{tab:axes} goes below 0.775.
Neither changing the estimator with the input frames held fixed (0.48)
nor changing the frames and readout with the network held fixed (0.41)
reaches the 0.26 to 0.33 of the full change, and
the ordering is not an artifact of error scale: Spearman
correlations and correlations standardized within EF bands reproduce it
(0.95, 0.78 and 0.28 for typical pairs within segmentation, within video
regression, and between pipelines).

Averaging within the segmentation pipeline gains nothing, but averaging
across pipelines does. An equal-weight average of the 16-frame video
network and the segmentation average gives 4.51. Greedy forward
selection over all trained models, choosing on a random half of the test
studies and scoring on the other half, gives 4.18 on that half. A stacked
regression, a second-stage ridge model that predicts EF from the two
pipelines' predictions, their disagreement, the spread of the BatchNorm
U-Net's predictions over dropout samples and two clip features
(brightness and amount of motion), was also fitted on a random half of the test
studies. On the other half it gives 4.34, against 4.54 for the
equal-weight average on the same studies. Averaging four 16-frame video
networks (three seeds and a variant trained with the Huber loss) with
the segmentation average gives 4.38 on all 1276 studies. The combined
estimator of Section~\ref{sec:methods} adds its components one at a
time. Two 32-frame video networks together reach 4.30,
adding the segmentation prediction at weight 0.20 gives 4.05, and the
linear recalibration gives \textbf{4.02}, with 87.5 percent category
accuracy and a correlation of 0.897 with the reference. With the two
64-frame networks of Section~\ref{sec:frames} instead, and the
segmentation weight refitted on validation to 0.25, the combination
reaches \textbf{3.92} (87.3 percent category accuracy, correlation 0.904);
the lower MAE does not raise category accuracy above the 32-frame
version's 87.5 percent. Against the two 64-frame networks alone (4.09),
the combination improves the MAE by 0.16 points (paired bootstrap 95
percent interval 0.06 to 0.27), of which the segmentation term accounts
for 0.14. Most of the improvement from 5.92 to 3.92, however, comes from
replacing the segmentation pipeline with the video one. Averaging three
video seeds (4.51) does as well as averaging one video network with the
segmentation average (4.51), so the gain from combining pipelines is real
but smaller than the gain from switching. A single video network
distilled from an ensemble of 16-frame models, that is, trained to
reproduce the ensemble's predictions on the training split, reaches 4.56
and needs no ensemble at inference.

Two experiments show that a low error correlation is not enough on its
own. Three classical estimators we built (contraction measured by
optical flow, temporal texture, and cavity-area curves) reach MAEs of
only 7.8 to 9.1, correlate at 0.76 to 0.91 with one another, and make the
ensemble worse when added (4.78 against 4.51). On MRI the direct
regression model's MAE (8.9) is far above the segmentation models' (3.2
and 4.0), and averaging the two pipelines likewise hurts (5.75 against
3.49 for the segmentation average). A second pipeline helps only when its
errors are both weakly correlated with the first pipeline's and
comparable in size.

\section{Number and order of input frames}
\label{sec:frames}

Let $k$ be the number of frames the video network receives per clip (16
in the main model, a common clip length in video recognition). Otherwise
identical networks trained with $k$ = 2, 4, 8, 16 and 32 frames at equal
intervals reach test MAEs of 7.14, 6.15, 5.45, 4.72 and 4.40 (one seed
each; the 32-frame value averages each clip with its mirror image and the
others do not). A power law with three parameters, two linear
coefficients and an exponent chosen by grid search,
$\mathrm{MAE}(k) = 2.94 + 5.52\,k^{-0.39}$, describes these five points
well ($R^2 = 0.997$). Before any 64-frame network existed, it predicted
4.03 at $k = 64$. The 64-frame network then measured 4.19 (also averaged
with its mirror image), 0.16 above the prediction, and refitting on all
six points gives
\begin{equation}
\mathrm{MAE}(k) \;=\; 3.37 \;+\; 5.22\,k^{-0.46}
\end{equation}
with $R^2 = 0.997$. At 128 frames (Section~\ref{sec:methods}) the error
rises to 4.44 instead of falling further.

The functional form is not well determined. A three-parameter hyperbola,
$a + b/(k+d)$, fits the five short-clip points slightly better (sum of
squared residuals 0.011 against 0.013) and predicted the 64-frame point
more closely (4.17). A saturating exponential predicted the 128-frame
result (4.43 against 4.44 measured), but it levels off by 32 frames and
predicted about the same value at 64 frames, where 4.19 was measured. We
therefore do not interpret the
exponent or the fitted asymptote. The measurements themselves show
diminishing returns that level off between 64 and 128 frames, by which
point a clip of frames at equal intervals covers most of a typical
study. The error there is still well above the variability of the
labels, about 2.8 points MAE, which we estimate by recomputing EF from
the dataset's volume tracings and comparing it with the reported clinical
value. Error also falls with the amount of training data: the 16-frame
network trained on a quarter of it reaches 6.74, and on either half 4.90
or 4.95, against 4.72 with all of it.

\textbf{Which frames.} At the short end of the curve, which frames the
network sees matters as much as how many. A network given only the two
traced frames, ED and ES, whose volumes define EF, reaches 4.88. That is
close to sixteen frames at equal intervals (4.72) and far better than two
frames at equal intervals (7.14). The steep left side of the curve is
therefore largely a matter of coverage: with few frames at equal
intervals the network often misses end-diastole and end-systole. Adding
frames first fixes that coverage and then averages out noise in
appearance. Choosing the right frames replaces the first effect but not
the second (4.88 with the two traced frames, 4.19 with 64 frames).
Placing the two traced frames inside a 16-frame clip improves on equal
spacing only slightly (4.65 against 4.72).

\textbf{Frame order.} We tested whether the video network needs its
input frames in temporal order by training a 16-frame network on clips
whose frames were rearranged by one fixed random permutation, applied
identically in training, validation and testing. Adjacent input frames
were then no longer neighbors in time. This network reached an MAE of
4.80, inside the range of three networks trained with different seeds on
ordered clips (4.67 to 4.84). Its difference from the first of those,
0.08 points, has a paired bootstrap 95 percent interval of $-0.11$ to
0.27, and its errors correlate with theirs (0.83 to 0.88) about as
strongly as theirs correlate with each other (0.84 to 0.91). Because the
permutation was the same for every clip, the network still received all
the temporal information and could in principle learn the reordering.
The experiment therefore shows that this network reaches its accuracy
without temporally adjacent frames being adjacent in its input; it does
not show that frame order carries no information. A new permutation for
every clip would remove the order information and is the stricter test,
which we have not run. A network trained on ordered clips does use order
at test time. Averaging its predictions with those for mirror-image clips
lowers its MAE slightly (4.72 to 4.65), while averaging over four
versions of each clip that include time-reversed ones (original,
mirrored, reversed, and both) raises it to 4.93, so reversing a clip
changes its predictions. The permutation result agrees with the
insensitivity to shuffled frames reported for echocardiography foundation
models\cite{cardiobench2026} and with EF estimation from single
frames.\cite{snapshot2025} How much a network trained on ordered clips
relies on order remains to be measured.

\section{Why the segmentation pipeline is limited}
\label{sec:mechanism}

Two experiments bear on where the shared error comes from, and a third
shows that the two pipelines also fail differently.

\textbf{Linear probes.} We fit ridge regressions from each network's
internal features to EF, giving both networks the same input, the two
traced ED and ES frames. For the video network we use its penultimate
features, those just before the final output layer. For the segmentation
pipeline we probe one seed of the BatchNorm U-Net at its bottleneck,
keeping coarse spatial structure (2$\times$2 pooling, with ED, ES and
difference features), and for both networks we choose the ridge penalty
by cross-validation. The video network's features predict held-out EF
with $R^2 = 0.73$ and the segmentation network's bottleneck features with
$R^2 = 0.52$, each roughly in line with the accuracy of its own pipeline.
The difference lies in what the networks represent. The training
objective, per-frame mask overlap against EF regression, is the likeliest
cause, but the two probed networks also differ in architecture,
pretraining and training input. We
probed one segmentation network; all five are trained on the same
per-frame objective, and we expect the same deficit in each. (A probe on a single
frame at equal spacing, averaged over all spatial positions and with an
unadjusted ridge penalty, gives a segmentation $R^2$ near zero. It is not
matched to the video probe and we do not use it.) A linear correction
from outside does not repair the deficit. A cross-validated ridge
regression from the video network's features to the segmentation
pipeline's signed error reaches a held-out $R^2$ of $-0.002$, and
subtracting its prediction leaves the segmentation MAE unchanged (6.11 to
6.15). The benefit of combining the pipelines lies in their predictions,
not in a linear correction that one network's features can supply for
the other.

\textbf{Training the segmentation network on EF.} We also tried to repair
the pipeline from inside. In one segmentation network the soft masks
(per-pixel probabilities rather than hard labels) of the traced ED and
ES frames give a differentiable EF, with the same area-based volume
estimate as the lighter evaluation, and this EF is trained against the
reported value, so the gradient of the EF error reaches the mask
weights. We trained it with two seeds. Both EF error and Dice worsened.
Under the lighter evaluation of Section~\ref{sec:methods}, used for both
models, the EF MAE rose from 6.0 to 7.8 and 7.5 for the two seeds, and
to 7.5 when their predictions are averaged. Their validation Dice, 0.90
and 0.91, was below the ordinary networks' (about 0.93), and the errors
of the averaged prediction stayed correlated with those of the ordinary
segmentation model (0.83, a value the shared readout may raise). The network appears to have met the EF
loss by distorting its masks rather than by recovering the missing
information. Its training was shorter than the ordinary networks' (15
epochs against 30) and used a single weight on the EF loss, and it was
scored by a readout that takes the largest and smallest of 16 evenly
spaced frames rather than the traced pair it was trained on. The
experiment therefore shows only that adding this EF loss to the mask loss
did not help under the lighter evaluation. It does not show that no EF loss
could remove the deficit.

\textbf{Robustness.} The two pipelines also fail differently under image
corruption. With the same corruptions applied to both (Gaussian noise
with standard deviation 18 on the 0 to 255 intensity scale, Gaussian
blur, and contrast reduced to 55 percent), noise raises the BatchNorm
U-Net's MAE from 6.11 to 15.1 but the video network's only from 4.72 to
5.44, while blur and reduced contrast cost the video network somewhat
more (1.8 and 2.2 points) than the segmentation model (1.0 and 1.6). The
noise result holds for all three video architectures (noise adds 0.7 to
1.2 points to each), and under heavier noise (standard deviation about
38) the video network still reaches 6.6. Blanking four of its sixteen
frames at test time costs 3.4, although a network trained on eight
frames loses only 0.7, so most of that cost probably comes from the
mismatch between training and testing. Spread within the segmentation
pipeline, meaning the disagreement between its seeds or its dropout
samples, detects inputs corrupted by the standard-deviation-18 noise well
(AUROC 0.95 to 0.97). Disagreement between the pipelines scores lower
(0.73), in a comparison that pairs these segmentation predictions with
video predictions under the heavier noise. No spread measure identifies
wrong-side calls near a cut point (Section~\ref{sec:decision}), so spread
is an alarm for unusual inputs rather than for wrong-side calls.

\section{Subgroups}
\label{sec:subgroups}

\begin{figure}[t]
\centering
\includegraphics[width=\textwidth]{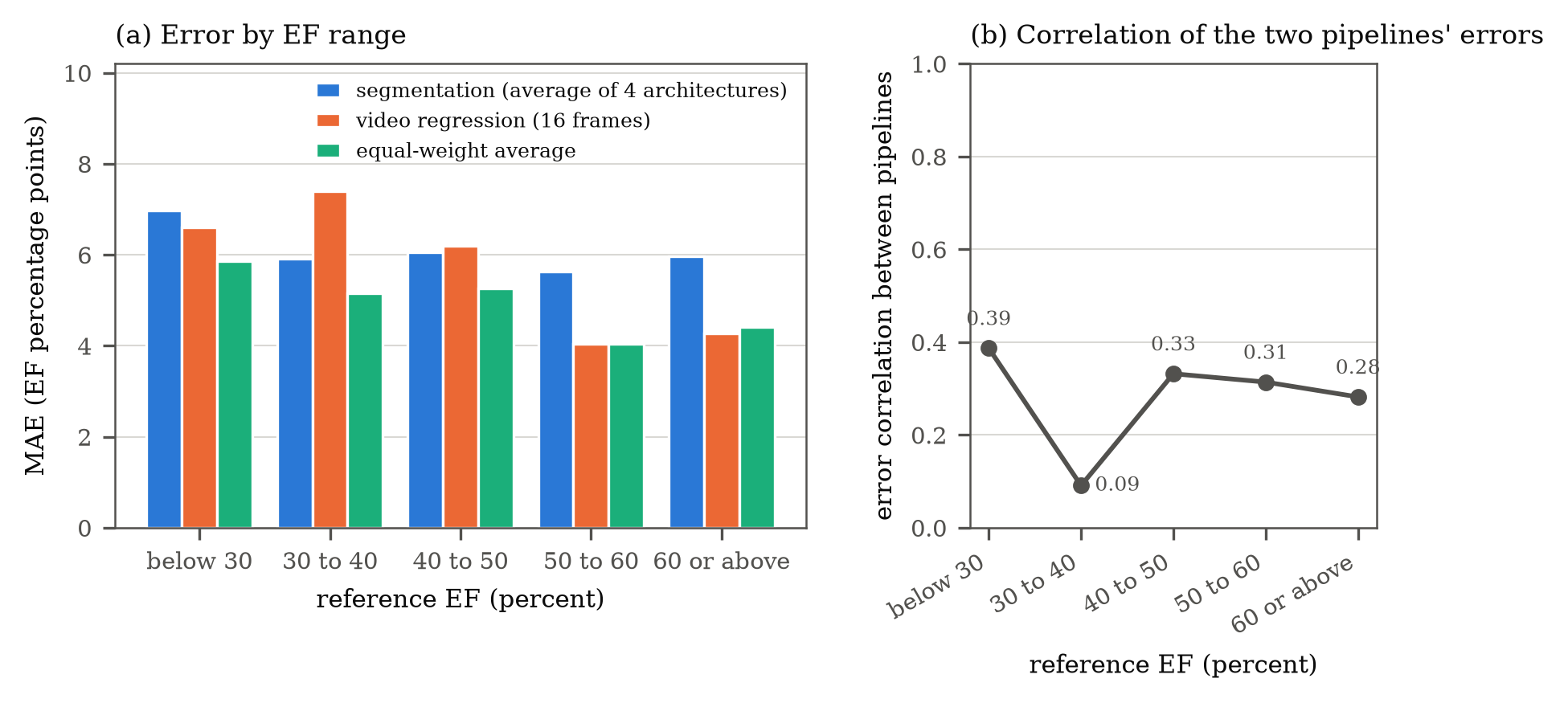}
\caption{(a) MAE by reference EF range for the segmentation models
(average of four architectures), the 16-frame video network and their
equal-weight average. (b) Correlation between the two pipelines' per-study
errors in each EF range; each range includes its lower bound. Each
pipeline is more accurate in a different range, and the correlation is
lowest in the 30 to 40 percent range.}
\label{fig:sub}
\end{figure}

The low correlation between pipelines does not depend on any single
stratum. The correlation between the 16-frame video network's errors and
those of the four-architecture segmentation average stays between 0.09
and 0.45 across EF ranges, thirds of heart size (end-diastolic volume),
frame-rate strata, and strata of brightness, contrast, motion and sector
size (Figure~\ref{fig:sub}). Neither pipeline
is best everywhere. The video network is clearly better where EF is
normal and hearts are small (4.0 against 5.6 at EF 50 to 60 percent; 4.7
against 6.9 in the smallest third of end-diastolic volumes). The
segmentation pipeline is better for EF between 30 and 40 percent (5.9
against 7.4), where the video network, whose predictions are pulled
toward the most common EF values, is least accurate. The equal-weight
average of the two is best, or within 0.15 of best, in every EF range.
The correlation between pipelines is lowest in that 30 to 40 percent
range (0.09), and there the average (5.2) is well below both pipelines
(5.9 and 7.4). On ACDC the pattern holds in four of the five diagnostic
groups. The error correlation between segmentation architectures ranges
from 0.55 (normal) to 0.95 (hypertrophic cardiomyopathy), and the
correlation between segmentation and direct regression is 0.44 or lower
in those four groups, indistinguishable from zero for hypertrophic
cardiomyopathy; in the group with right-ventricular abnormalities the two
are similar (0.59 and 0.56). On the equal-weight average, the prior-based
score of Section~\ref{sec:decision} is strong near the 50 percent cut
point (AUROC 0.74) but close to chance when pooled over the 35 and 40
percent cut points (0.51) if its error width (Section~\ref{sec:decision})
is the one calibrated for the segmentation pipeline. That width, and
possibly the prior, should be recalibrated for each estimator before the
decision support method is applied to it.

\section{Decision support with the new estimators}
\label{sec:decision}

Our companion paper\cite{iyer2027} shows that measures of spread cannot
rank which near-threshold studies have been placed on the wrong side of a
cut point, and the new estimators behave accordingly. We score each
signal by its AUROC for ranking wrong-side calls among studies near a cut
point. Disagreement between the two pipelines scores 0.53, the spread
across a five-model ensemble of different architectures 0.535, and the
spread of the video network over test-time augmentations 0.47, all at
chance, as the companion analysis predicts for any uncertainty measure
centered on the prediction. The companion paper's prior-based score is
the posterior probability that the true EF lies on the other side of the
cut point, computed from a normal model of measurement error, whose
standard deviation we call the error width, and from the population
distribution of EF; in conformity assessment this quantity is called the
specific risk.\cite{jcgm106} It works with every estimator we tested:
AUROC 0.674 near the cut points on the equal-weight average with a
recalibrated error width, and 0.664 on the average of four video networks
with the segmentation average (MAE 4.38, Section~\ref{sec:axes}), using
the segmentation pipeline's error width, against about 0.5 for every
spread measure. It also needs little labeled data. A
prior built from the predictions for one hundred unlabeled studies, in
place of their reference values, scores 0.740 near the cut points,
against 0.761 for a prior built from reference labels. Twenty-five
unlabeled studies give 0.728, and priors taken from other datasets give
0.732 (ACDC, a different modality) and 0.699 (CAMUS). The score is
insensitive to the error width on the narrow side (0.744 at half the
width) and declines gradually as the width grows. A preliminary result on
ACDC suggests a further improvement: building the prior separately for
each diagnostic group raises the AUROC near the cut points from 0.81 to
0.90 under five-fold cross-validation, although with only 55 studies near
a cut point this needs replication.

\section{Limitations}

The segmentation loss and training-data rows of Table~\ref{tab:axes} use
the lighter evaluation (Section~\ref{sec:methods}), so they are weaker
evidence than the architecture and seed comparisons, which use the full
pipeline; running those variants through the full pipeline would settle
this. The segmentation network trained on EF was also scored only through
the lighter evaluation, after half as many training epochs as the others
(Section~\ref{sec:mechanism}). The main video results come from one echocardiography
dataset, although with three architectures, and on CAMUS we trained a
single video network. On cardiac MRI the direct regression model remains
less accurate than segmentation (MAE 8.9 against 3.2), but its errors are
highly reproducible across seeds (Cronbach's alpha 0.95 over three
seeds), so the low correlation between pipelines there reflects the
estimators rather than noise; a stronger MRI regression model is the
clearest gap. Our replications of the near-threshold pattern for
end-diastolic and end-systolic volume used a crude volume calibration, so
they test the companion paper's negative result but not its remedy. A
video network that predicts the volumes alongside EF leaves EF accuracy
unchanged (4.77 against 4.72), but its volume errors remain correlated
with the segmentation pipeline's (0.71 to 0.77 after linear calibration),
so the benefit of changing pipeline, as measured here, is specific to EF.
The frame-count curve mixes evaluation protocols
(Section~\ref{sec:frames}), and the 128-frame network handles
normalization differently, so the point where the curve levels off is
approximate. The frame-order experiment used one fixed permutation, and
the combined estimators' frame counts were chosen with knowledge of test
results (Section~\ref{sec:methods}). Clinical cost ratios elicited from
cardiologists remain for the camera-ready version. Finally, a pixel-level
screen for near-duplicate videos between the test and training sets found
none among the 1277 test videos, so retrieval does not explain the video
network's accuracy.

\renewcommand{\refname}{REFERENCES}

\end{document}